%% file: main.tex
\documentclass[10pt,twocolumn,letterpaper]{article}
\usepackage[pagenumbers]{cvpr}
\ifdefined\pdfminorversion\pdfminorversion=7\relax\fi
\usepackage{microtype}
\usepackage{mathtools}
\usepackage{tabularx}
\usepackage{array}
\DeclareMathOperator{\sg}{sg}
\definecolor{linkblue}{rgb}{0.15,0.39,0.62}
\usepackage[breaklinks,colorlinks,allcolors=linkblue]{hyperref}
\hypersetup{
  pdftitle={PARIS: A Physical Agent-in-the-Loop Recursive Improvement System for High-Precision Robotic Manipulation},
  pdfauthor={Tongqing Chen, Hang Wu, Jiasen Wang, Guozhao Huang, Jia Li, Xiaopeng Xie, Xiaotao Li}
}
\title{PARIS: A Physical Agent-in-the-Loop Recursive\\
Improvement System for High-Precision Robotic Manipulation}
\input{authors}
\makeatletter
\g@addto@macro\@maketitle{\input{sections/00_teaser}}
\makeatother
\begin{document}
\maketitle
\input{sections/00_abstract}
\input{sections/01_introduction}
\input{sections/02_related_work}
\input{sections/03_method}
\input{sections/04_experiments}
\input{sections/05_conclusion}
\clearpage
\input{sections/06_llm_usage}
{\small

\input{main.bbl}
}
\clearpage
\appendix
\input{sections/appendix}
\end{document}

%% file: authors.tex
\author{%
  Tongqing Chen$^{1,2}$\qquad Hang Wu$^{2,}$\thanks{Corresponding author\enspace\href{mailto:wuhang@tars-ai.com}{\textcolor{black}{\texttt{wuhang@tars-ai.com}}}}\qquad Jiasen Wang$^{2}$\qquad Guozhao Huang$^{2}$\\[3pt]
  Jia Li$^{2}$\qquad Xiaopeng Xie$^{2}$\qquad Xiaotao Li$^{2}$\\[5pt]
  \normalsize $^{1}$Tsinghua University \qquad $^{2}$TARSBOT%
}

%% file: sections/00_teaser.tex
\begin{minipage}{\textwidth}
\centering
\captionsetup{hypcap=false}
\includegraphics[width=\textwidth]{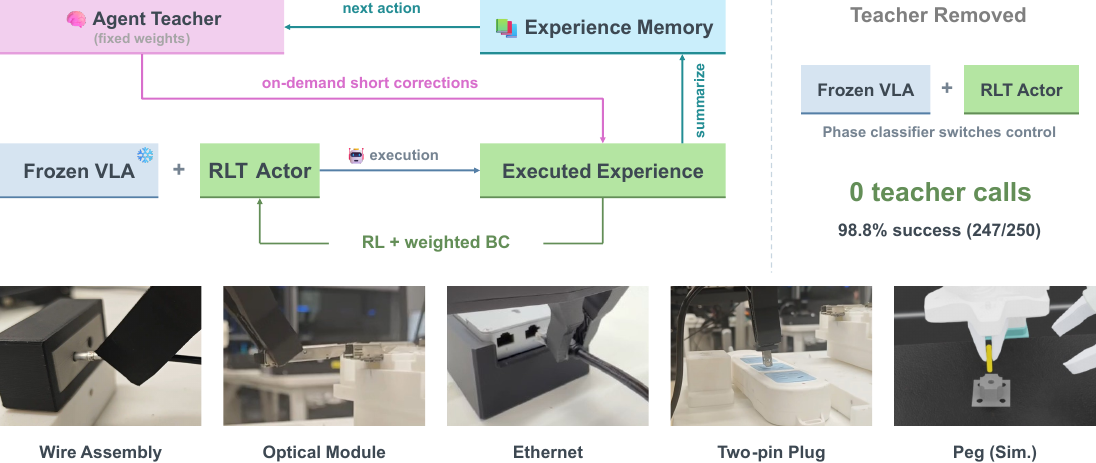}
\captionof{figure}{\textbf{Learning from interventions and deploying without the teacher.}
Physical outcomes refine the experience component of task memory across episodes, while executed corrections train the RLT student. At deployment, a learned phase classifier switches between the frozen VLA and RLT without teacher calls. The full system succeeds in 247/250 teacher-disabled attempts across four physical task families and simulated peg insertion.}
\label{fig:teaser}
\end{minipage}\par\vspace{8pt}

%% file: sections/00_abstract.tex
\begin{abstract}
Pretrained vision--language--action (VLA) policies handle routine manipulation, while precision-critical stages often require corrective experience. We introduce PARIS, a physical agent-in-the-loop recursive improvement system that connects on-demand teaching to teacher-free deployment. A phase classifier trained on human warmup annotations switches between the VLA and a lightweight RL Token (RLT) policy during online training and deployment. A separate request head asks for help at difficult RLT states only during the critical stages of online training. A multimodal teacher agent observes the scene, examines policy proposals, and executes short corrections with physical feedback. An execution-aligned interface records the actions that actually ran across takeovers and handbacks. These interactions update the RLT policy and the experience stored in task memory, while VLA and teacher weights remain frozen. To handle corrections of varying quality, we reuse the existing critic to estimate teacher-agent advantage and adjust strictly positive teacher-action behavioral cloning weights, while retaining VLA support regularization on autonomous actions. Deployment retains VLA, RLT and the phase classifier, with no teacher calls or teacher-token costs. Full PARIS achieves 247/250 teacher-disabled successes from full-task initial states across four physical task families and simulated peg insertion, averaging 98.8\% versus 76.8\% for geometric support behavior regularization (GSBR) without corrections and 73.2\% for the task-finetuned base policy.
\end{abstract}

%% file: sections/01_introduction.tex
\section{Introduction}
\label{sec:intro}
A generalist manipulation policy can bring a connector close to its socket and still fail at the last few millimeters. Small alignment errors, occlusion, and contact-induced motion require corrections absent from nominal trajectories. Online reinforcement learning can adapt these critical stages~\cite{luo2024hilserl,xu2026rlt}, but collecting useful recovery experience often depends on a person taking control. This leaves an operator responsible for recognizing and correcting the states in which the learner most needs help.

A multimodal reasoning agent can inspect observations, examine a policy proposal, execute a short adjustment, and revise it after physical feedback~\cite{jia2026agp,chen2026amp}. Keeping that teacher in control throughout a critical stage adds deliberation and model calls even where a local policy can act. Moreover, an assisted success does not establish that the learner acquired the correction. Our objective is to concentrate reasoning at difficult RLT states and transfer its useful effects into a locally deployed policy.

We introduce \textbf{PARIS} (Physical Agent-in-the-Loop Recursive Improvement System). A frozen VLA handles routine stages, and RLT controls precision-critical stages. A phase classifier learns from human warmup annotations and automatically switches VLA/RLT control during online training and deployment. During online training, a separate request head identifies critical-stage states that precede a corrective takeover or failure. Astra (\texttt{gpt6-astra}) supplies short corrective chunks, using task memory, observations, policy proposals and interaction history to revise its actions. Executed experience updates RLT, while intervention records and human-scored outcomes refine the experience component of task memory for subsequent teacher sessions. Teacher weights remain fixed. Figure~\ref{fig:teaser} illustrates this training-to-deployment distinction.

\begin{figure*}[t]
\centering
\includegraphics[width=\textwidth]{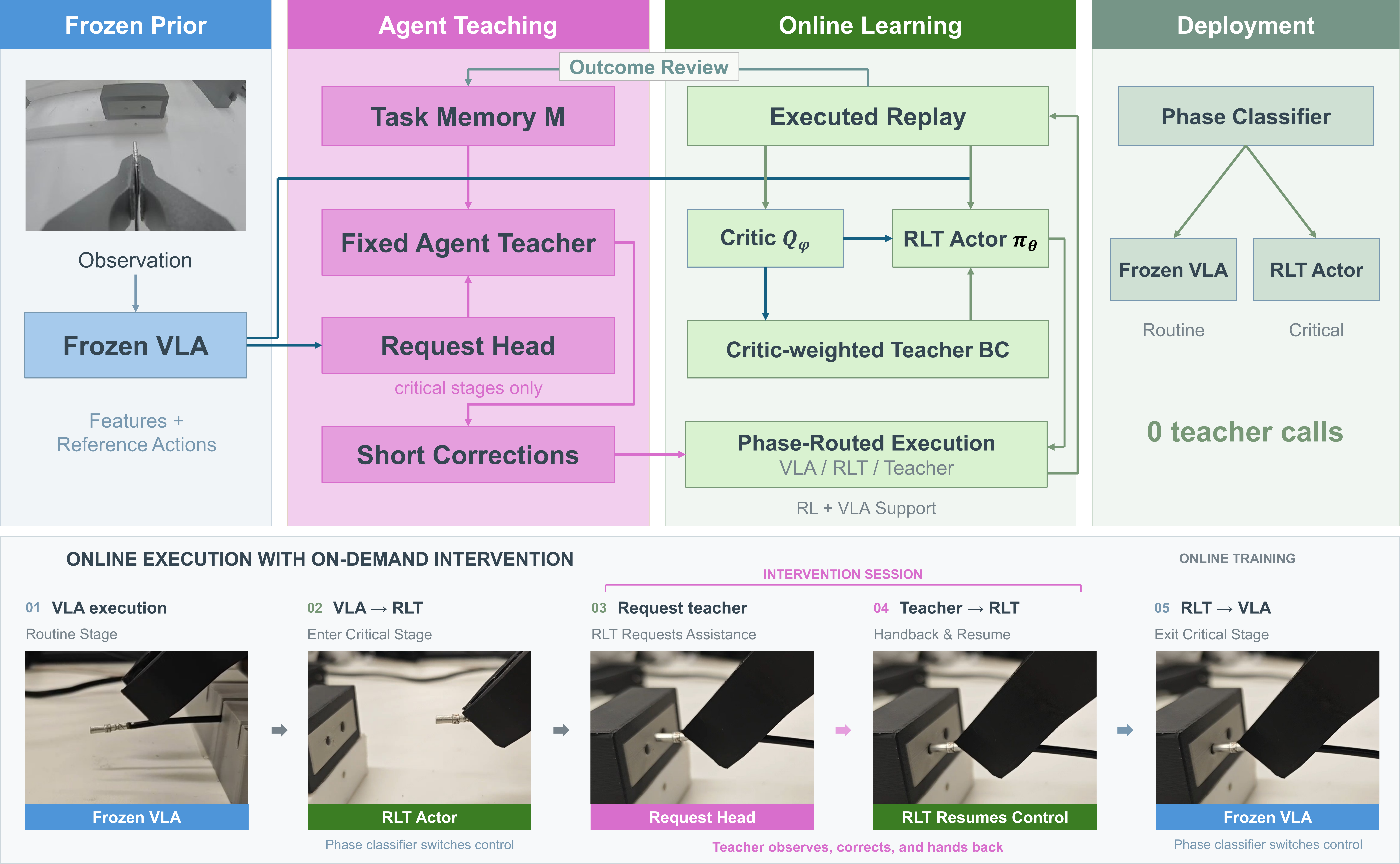}
\caption{\textbf{On-demand teaching and execution-aligned learning.} Online critical-stage requests invoke the fixed teacher. Executed actions enter replay, and outcome reviews refine accumulated experience in task memory. The critic weights BC on eligible corrections, and VLA support regularizes autonomous actions. Deployment uses VLA, RLT and phase classification without teacher calls. Bottom: routine VLA execution, critical-stage RLT, teacher request and correction, handback to RLT, and return to VLA.}
\label{fig:system}
\end{figure*}

The interface between teaching and learning must follow physical execution. A teacher reply can become stale, only part of a proposal may run, and handback can leave RLT in a state reached by another controller. PARIS aligns observations, command ownership and replay with the actions that actually ran. This handoff-aware organization preserves usable experience without adding a learned history encoder to the current RLT input. Execution records and teacher interaction history serve different roles from the student's policy features.

Correct data alignment alone does not make every teacher action an equally useful imitation target. A correction may contain redundant exploration or unsuccessful attempts. We therefore reuse the existing critic to compare an executed teacher-agent action window with the current student's proposal at the same state. For complete teacher-only windows, positive advantage increases the behavioral cloning (BC) weight, zero advantage leaves it unchanged, and negative advantage reduces it while keeping it positive. Geometric support behavior regularization (GSBR) retains a fixed coefficient for autonomous actions.

RLT provides compact adaptation~\cite{xu2026rlt}, BEE learns from interventions over a frozen VLA~\cite{zhao2026bee}, and ActionOPD transfers black-box decisions without imitating reasoning tokens~\cite{yuan2026actionopd}. PARIS links on-demand physical teaching to learning from imperfect corrections. We evaluate student learning with the teacher disabled and assess memory refinement through teacher intervention success with teacher weights and the RLT checkpoint fixed. Full PARIS records 247/250 teacher-disabled successes from full-task initial states, a five-task mean of 98.8\% versus 76.8\% for GSBR without corrections and 73.2\% for the task-finetuned $\pi_{0.5}$ base policy. Separate wire assembly/peg controls assess critic weighting, teacher context and memory refinement.

Our contributions are:
\begin{enumerate}[leftmargin=*,itemsep=2pt,topsep=3pt]
\item \textbf{On-demand, execution-aligned agentic teaching.} We connect selective critical-stage interventions, replay aligned with executed actions, and cross-episode memory updates to train a local RLT student and condition subsequent teaching, with teacher-free deployment.
\item \textbf{Critic-weighted learning from corrections.} We reuse the existing critic to assign bounded, strictly positive BC weights to executed teacher actions while retaining independent VLA support regularization. We compare objectives from a common initialization and shared warmup trajectories, with each student collecting its own online data.
\end{enumerate}

%% file: sections/02_related_work.tex
\section{Related Work}
\label{sec:related}
\subsection{VLA adaptation and intervention learning}
Pretrained VLAs support general manipulation~\cite{kim2024openvla,black2024pi0,physicalintelligence2025pi05}, motivating methods that adapt their behavior through experience. RECAP learns from autonomous experience and expert corrections~\cite{amin2025recap}; DSRL, RLT and eRLT adapt noise distributions, compact policy components and token routing, respectively~\cite{wagenmaker2025dsrl,xu2026rlt,huang2026erlt}. DAgger and HG-DAgger collect supervision on learner-visited states~\cite{ross2011dagger,kelly2018hgdagger}, while SERL and HIL-SERL combine robot RL with demonstrations and corrections~\cite{luo2024serl,luo2024hilserl}. BEE models correction distributions for adaptive constraints~\cite{zhao2026bee}, and OopsieRecover derives semantic steering costs~\cite{bahety2026oopsierecover}. Query timing, intervention allocation and calibrated failure forecasts further guide assistance~\cite{timelydagger2026,lin2026uniintervenepp,podolinsky2026calibratedprobing}.

The quality of corrective supervision also matters. SiLRI adapts constraints, ReTVL reweights demonstrations and ROVE uses optimistic values to learn from imperfect interventions~\cite{zhao2025silri,qin2026retvl,xiao2026rove}. PARIS uses selective agent corrections to train a lightweight RLT student over a frozen VLA. Its existing critic supplies bounded teacher-action BC weights, while VLA support regularization remains independent on autonomous actions~\cite{xu2026gsbr}.

\subsection{Agentic teaching and policy distillation}
Agentic manipulation extends reasoning--interaction loops~\cite{yao2022react} to physical control and persistent experience~\cite{jia2026agp,chen2026amp,su2026astra}. TILDE and UniIntervene combine interventions with reward-based triggering or retrieved recovery targets~\cite{lu2026tilde,deng2026uniintervene}; PLD and REPAIR transfer specialist behavior to VLAs~\cite{xiao2025pld,jiang2026repair}. ActionOPD transfers decisions without reasoning-token imitation~\cite{yuan2026actionopd}. These works motivate transferring the effects of deliberative teaching into policies that can act locally.

Control handback is also part of this transfer. RoboDoctor refreshes history at handback~\cite{yu2026robodoctor}, and Local Recovery Supervision evaluates teacher-free continuation~\cite{zhang2026localrecovery}. Distilled recovery rules, verified code corrections and reusable skills also amortize agent reasoning~\cite{ceder2026teachingtree,zhang2026re0,reskill2026}. PARIS learns from executed continuous-action corrections across takeovers and handbacks. Its replay follows physical execution, and student-policy evaluation and deployment disable teacher inference.

\subsection{Physical self-improvement and memory}
Physical improvement systems target bottleneck subtasks, automate learning operations, discover tasks or refine recovery skills~\cite{su2026parts,xiao2026enpire,fang2026find,liu2026recova}; related systems co-evolve code and skills or combine diagnosis, refinement and retention~\cite{song2026embodiedrsi,yang2026compoundingrsi}. Visual rewards and iterative reasoning provide additional feedback for improvement~\cite{wang2024rlvlmf,lee2026roboreward,r3v2024,verifine2026}.

Reflexion and SimplEvo retain textual experience without teacher-weight updates~\cite{shinn2023reflexion,simplevo2026}. PARIS likewise refines accumulated experience within task memory while keeping teacher weights fixed. We assess this refinement through teacher intervention success with a fixed RLT checkpoint, separating teacher improvement from student learning; recursive-improvement evaluation is also studied in Flex-RSI~\cite{flexrsi2026}. Teacher context remains separate from student inputs, mindful of temporal shortcuts in memory-augmented policies~\cite{memory_clock2026}.

%% file: sections/03_method.tex
\section{Method}
\label{sec:method}
PARIS connects on-demand Astra teaching to execution-aligned RLT learning. Replay stores executed critical-stage transitions, and the existing critic estimates task value. We reuse this critic to weight behavioral cloning (BC) of executed teacher-agent corrections.

\subsection{Problem setting and control roles}
Let $o_t$ contain camera observations and measured robot state, and let $\ell$ denote the task instruction.
A frozen VLA provides a representation $z_t$ and a reference action chunk $\bar a_t$.
The actor $\pi_\theta$ takes $x_t=(z_t,\bar a_t)$ as input. It projects the features and flattened reference chunk, then predicts $H=10$ actions with an MLP. Each action contains nine learned end-effector pose channels: 3D translation increments and a 6D rotation representation. During RLT control, the frozen VLA supplies the 1D gripper command. Our configuration excludes absolute proprioception from actor/critic inputs; measured pose still supports action conversion. No learned history token is added. The critic takes frozen features $\xi_t$ and a candidate action window.
A learned phase classifier predicts $p_t$, distinguishing routine execution from the precision-critical stage. It uses frozen VLA features and an MLP with hidden widths 128 and 64 and GELU activations. During warmup, a human marks entry into and exit from the critical stage; these boundaries define routine/critical phase labels for training the classifier. During online training and deployment, its predictions automatically switch between VLA and RLT. Phase classification is separate from requesting teacher assistance.
Let $c_t$ denote the VLA and RLT proposals available to Astra. During online training,
\begin{equation}
\pi_{\mathrm{ctrl}} =
\begin{cases}
\pi_T(\cdot\mid o_t,\ell,c_t,h_t,M_e), & g_t=1,\\
\pi_{\mathrm{VLA}}, & p_t=\mathrm{routine},\; g_t=0,\\
\pi_\theta, & p_t=\mathrm{critical},\; g_t=0,
\end{cases}
\label{eq:routing}
\end{equation}
where $g_t$ denotes an active intervention and $h_t$ its within-session history. Task memory $M_e=(K,L_e,E_e)$ comprises prepared context, accumulated lessons and supporting intervention evidence. Initially, $M_0=(K,\emptyset,\emptyset)$, with prepared context but no cross-episode experience.
Teacher requests are enabled only during online training in a predicted critical stage. Astra is not invoked during warmup or deployment; at deployment $g_t=0$, while the phase classifier remains active.
Once a takeover is accepted, the teacher has control priority until it releases the session, regardless of phase predictions. After release and human approval, phase-based VLA/RLT routing resumes. The intervention flag $g_t$ is not independently toggled at every low-level command.
Leaving a critical stage and completing the full task are separate events.
Figure~\ref{fig:system} summarizes control and learning.

\subsection{Requesting corrective assistance}
A small request head $q_\omega(z_t)$ predicts whether an observed autonomous state precedes a corrective takeover or failure event.
The head shares frozen features with RLT but has its own trainable parameters. A learned 32-dimensional projection, layer normalization and GELU activation feed a scalar binary-classification readout.
For the first eligible event at step $E$, the positive window is $L<E-t\leq U$; the final $L$ steps are negative for \emph{starting} an automatic intervention.
This encourages an earlier request and does not label late states as safe or irrecoverable.
We use $L=30$ and $U=90$ execution steps.
Human-controlled anchors, incomplete future windows, ambiguous events and automatically triggered takeover boundaries are excluded from this supervision.

The request head augments uniformly sampled replay batches with recent eligible samples for its own updates. Class-balanced BCE and event-source/recency weights handle label imbalance and changing data relevance. Appendix~\ref{app:request} describes threshold calibration on held-out episodes for wire assembly and simulated peg insertion. Only fresh active-episode predictions can trigger requests. The request head is trained independently of the critic.

\subsection{Teacher intervention and task memory}
\begin{figure*}[t]
\centering
\includegraphics[width=\textwidth]{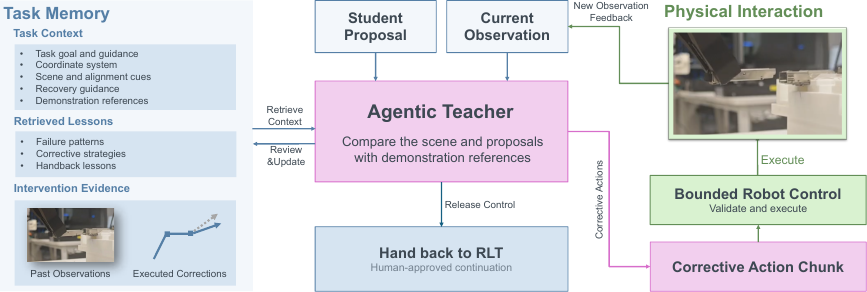}
\caption{\textbf{Teaching with task memory and physical feedback.} The teacher combines prepared context, retrieved lessons and intervention evidence with observations and student proposals. Robot execution returns physical feedback. ``Review \& Update'' denotes between-episode updates from executed interventions and human outcomes; memory stays fixed within sessions. RLT handback shows human-approved continuation while critical; routine phases use VLA.}
\label{fig:harness}
\end{figure*}

Figure~\ref{fig:harness} shows teaching with task memory, physical feedback and control handback.

Prepared context $K$ contains task goals, coordinate conventions, alignment and recovery guidance, and demonstration references. Lessons $L_e$ and evidence $E_e$ accumulate across interventions. The evidence panel represents archived observations and executed corrections; demonstration references belong to $K$. Selected evidence records and references accompany retrieved lessons.
The teacher uses the fixed model \texttt{gpt6-astra}, with no teacher-weight updates. It receives the selected task-memory context, current images, measured pose, VLA/RLT proposals $c_t$ and within-session history $h_t$.
It can reuse a candidate prefix, modify a proposal, or generate a new corrective chunk.
Bounded robot control validates and executes each corrective chunk, then returns a new observation and execution feedback.
This action--observation loop lets the teacher adjust subsequent corrections using the robot's physical response.
The robot holds during model inference. Astra releases control independently of the human's decision to continue or end the episode. Approved continuation uses phase routing: RLT while critical, otherwise VLA.
A single control owner and invalidation of stale plans maintain a consistent handover between RLT and the teacher. Queries, response arrivals and accepted takeovers are separate events. Student and teacher commands share a calibrated action interface. A takeover invalidates pending policy plans; stale replies cannot become new motion commands. Handback discards unexecuted suggestions and obtains a fresh observation before local control resumes.

Each executed command is paired with its preceding and following observations and its control source.
Only aligned execution records enter replay; proposed but unexecuted commands and observation-only waits are not action labels.
If only a prefix of a proposed chunk runs before handback, replay retains that executed prefix and the resulting observed state, rather than the unused suffix.
The teacher's exit from a session is recorded separately from a verified recovery outcome.

Every three completed training episodes, we review the latest three intervened episodes and human outcomes to update lessons and evidence between episodes; prepared context stays fixed. Reviews use measured states, executed actions, control sources, teacher decisions, receipts and selected images. Lessons retain task, confidence, evidence references and revision provenance. Bounded, task-filtered experience and prepared context condition later Astra sessions; replay separately updates RLT.
The memory version remains fixed within each intervention session. Teacher history and memory condition subsequent teaching; neither is appended to the student's actor input.

\subsection{Learning from executed teacher corrections}
\label{sec:correction-learning}
\paragraph{Replay and task value.}
Training uses a sparse terminal reward supplied by a human judgment: task success receives 1 and failure receives 0, with zero intermediate rewards. The existing critic learns discounted return from these outcomes and executed transitions.
Actor--critic training samples uniformly from replay, without fixed quotas by control source. Replay retains aligned critical-stage segments, separated by routine execution or unobserved gaps. Windows contain $H$ recorded actions; a short terminal tail repeats its last action, pads rewards with zeros and stores valid length $k$. Nonterminal incomplete tails are not padded. The critic consumes the fixed-size recorded window.

For padded rewards $\tilde r_j$ and replay terminal flag $d$, the implemented target is
\begin{equation}
\begin{split}
y_Q={}&\sum_{j=0}^{H-1}\gamma^j\tilde r_j\\
 &+(1-d)\gamma^H\min_i Q^-_i(\xi',\pi^-_\theta(x')).
\end{split}
\label{eq:task-target}
\end{equation}
Nonterminal windows have $k=H$; terminal padding has $d=1$. Valid-length masks govern behavioral regularization, not critic inputs. Holds add no action steps. A final outcome may be carried onto the last retained critical transition when the scored tail is excluded. This convention uses RLT bootstrapping, not a whole-task VLA/RLT target. Appendix~\ref{app:replay} details the boundary rules and limitations.

Teacher transitions also supply BC targets. The reference RLT objective uses a fixed weight for action MSE and retains action-difference supervision. Agent records reuse the HUMAN/MIXED training channel, but raw provenance distinguishes teacher-agent corrections from human demonstrations and corrections. Only agent-origin targets receive the weighting below; a HUMAN label alone is insufficient to select them.

\paragraph{Critic weighting of teacher BC.}
\label{sec:teacher-bc}
For an eligible teacher action window $a_t^T$, evaluate the recorded correction and the current student's chunk at the same observed state using the existing target critic:
\begin{equation}
\begin{split}
 \widehat A_t^T={}&\bar Q^-(\xi_t,a_t^T)\\
 &-\bar Q^-(\xi_t,\sg[\pi_\theta(x_t)]),\\
 u_t={}&\sg\!\left[\tfrac12+\sigma(\widehat A_t^T/\tau)\right].
\end{split}
\label{eq:teacher-weight}
\end{equation}
Here $\bar Q^-$ averages the existing target Q heads, $\sigma$ is the logistic sigmoid, and $\sg$ stops gradients through the score. We set $\tau=0.1$. The multiplier lies in $(0.5,1.5)$ and equals 1 at zero advantage. Larger teacher advantage strengthens BC; lower teacher value weakens it without removing supervision. Bounded modulation limits the effect of inaccurate values. The score is a value estimate rather than a calibrated intervention-success probability.
Both candidates use the same normalized action space and horizon. Weighted BC does not backpropagate through the critic or comparison action; the critic continues to learn from the task-value target in Eq.~\ref{eq:task-target}.

Let $\ell_T$ be action MSE over valid agent-origin slots. Teacher-target action-difference terms receive the same detached multiplier. During warmup, $u_t=1$; adaptive weighting starts in online training. Scoring uses complete, agent-only windows; mixed-source and padded windows retain $u_t=1$.

\subsection{VLA support regularization}
\label{sec:gsbr}
We adapt Geometric Support Behavior Regularization (GSBR)~\cite{xu2026gsbr} on valid autonomous-source slots.
Given $N_{\mathrm{ref}}$ frozen-VLA samples $\{\bar a^{(j)}\}$, let $d_{\mathcal A}$ be RMS distance in normalized action coordinates over valid autonomous-source slots $\mathcal A$.
The support radius $\rho$ is a quantile of the references' nearest-neighbor distances, and
\begin{equation}
 \mathcal L_G(x,a)=
 \left[\min_{1\leq j\leq N_{\mathrm{ref}}} d_{\mathcal A}(a,\bar a^{(j)})-\rho(x)\right]_+^2.
\label{eq:gsbr}
\end{equation}
A whole chunk selects one reference; an empty $\mathcal A$ contributes zero.
We use $N_{\mathrm{ref}}=8$ and the 95th percentile. The GSBR batch average weights each window by its number of valid autonomous slots.
Critic weighting leaves GSBR unchanged. The support penalty and teacher BC are accumulated separately while preserving valid-action normalization.

The actor objective is
\begin{equation}
\begin{split}
 \mathcal L_\pi={}&-\lambda_Q\mathbb E_x[\bar Q(\xi,\pi_\theta(x))]\\
 &+\lambda_G\mathbb E_x[\mathcal L_G(x,\pi_\theta(x))]\\
 &+\lambda_T\mathbb E_t[u_t\ell_T]+\mathcal L_{\mathrm{aux}}(u).
\end{split}
\label{eq:actor-loss}
\end{equation}
Here $\bar Q$ averages the online critic heads. The TD target uses the minimum over target heads. The base BC coefficient is $\lambda_T=10.0$ during warmup and $5.0$ online. Thus eligible online agent-action BC has coefficient $5u_t\in(2.5,7.5)$. The support penalty keeps $\lambda_G=5.0$ and its valid-action normalization in both phases. $\mathcal L_{\mathrm{aux}}(u)$ includes human supervision and action-difference losses. Human action BC follows the same base schedule without advantage weighting; agent-dependent difference terms receive $u_t$ while retaining their own coefficient. Autonomous-only difference terms are unchanged across objective controls. No additional value model or local-outcome supervision is introduced.

\subsection{Experience refinement and deployment}
Executed experience updates RLT; outcome reviews refine the experience component of task memory for later teacher sessions. We evaluate student learning with the teacher disabled and the benefit of accumulated experience with teacher weights and the student checkpoint fixed.

Deployment retains VLA, RLT, the learned phase classifier and the action adapter; teacher inference, memory retrieval, the request head and training critics are excluded. Full-stack deployment cost remains to be measured.

%% file: sections/04_experiments.tex
\section{Experiments}
\label{sec:experiments}
We first test whether students can complete full tasks with Astra disabled. We then compare training with different sources of correction, BC objectives and request rules. Finally, we hold the student fixed to measure how task memory affects Astra's ability to recover from difficult states.

\subsection{Tasks and evaluation protocol}
\label{sec:tasks}
We use a custom robot equipped with a wrist camera and a fixed-view camera, with no tactile sensing. The four physical tasks are wire assembly, optical-module insertion, Ethernet connection and Chinese two-pin plug insertion. We simulate peg insertion in Isaac Lab. The controller runs at 30~Hz. During autonomous critical stages, RLT predicts the nine pose channels of each command, comprising a 3D translation increment and a 6D rotation representation. The frozen VLA controls the gripper.

For each task, we fine-tune pretrained $\pi_{0.5}$~\cite{physicalintelligence2025pi05} on 200--600 demonstration trajectories using eight 80~GB NVIDIA A800 GPUs. The resulting policy serves as both the VLA baseline and the frozen backbone for RLT. Online training uses two 24~GB RTX~4090 GPUs. One runs VLA/RLT inference and actor--critic updates. The other runs a frozen VLA replica to extract replay features and generate GSBR reference actions asynchronously.

During warmup, a human marks entry into and exit from the critical stage. The phase classifier learns from these labels and switches control between VLA and RLT during online training and deployment. The request head can call Astra only during a critical stage of online training. A human assigns a terminal reward of 1 for success and 0 for failure.

\input{tables/main_comparison}

Warmup uses 5,000 transitions and 20,000 optimization updates. The actor and critic use Adam at $10^{-4}$ throughout. We use AdamW with weight decay $10^{-4}$ for the phase classifier and $10^{-3}$ for the request head. Both use a learning rate of $10^{-3}$ during warmup and $10^{-4}$ online. Training ends after 60,000 additional updates (80,000 total) or earlier if a teacher-disabled check reaches 100\% success. We freeze the checkpoint at termination. The final test trials play no role in training, memory updates or checkpoint selection.

\paragraph{Evaluation protocol.}
For each method and task, we evaluate one final checkpoint on 50 teacher-free trials. Each trial starts from the full-task initial state with randomized workpiece placement. A human verifies that the connector or peg is fully inserted into its slot within 40~s. All retries share this time limit. An operator may end a trial early if success appears impossible. Any human intervention immediately counts as a failure within the 50 trials. Timeouts and unsuccessful early stops also count as failures. We track reset failures separately.

\subsection{Teacher-free performance}
PARIS succeeds in 247/250 trials (98.8\%), including 197/200 physical trials (98.5\%) and 50/50 simulated trials (Table~\ref{tab:integration}). It exceeds GSBR without corrections (192/250, 76.8\%) by 22.0 percentage points and the task-finetuned VLA (183/250, 73.2\%) by 25.6 points. Optical-module insertion accounts for 34 of the 55 additional successes over GSBR without corrections, rising from 14/50 to 48/50.

Human-guided GSBR achieves 249/250 (99.6\%), including 199/200 physical successes. The gap of two successes does not establish equivalence. These results describe single checkpoints and do not measure variation across training runs. The full-system comparison cannot isolate the effects of critic weighting or memory refinement.

\subsection{Teaching and distillation comparisons}
The GSBR baselines use our $\pi_{0.5}$-based RLT implementation with geometric support regularization~\cite{xu2026gsbr}. The no-correction, human-correction and PARIS conditions use the same warmup budget, maximum online optimization-update budget and early-stopping rule specified in Sec.~\ref{sec:tasks}. All three use the same student architecture, initialization, preparation data, interfaces, reward and routing. Human and Astra corrections share the request rule, takeover limits and handback procedure.

\input{tables/bc_ablation}

\paragraph{Critic weighting.}
On wire assembly and simulated peg insertion, students share initial weights and warmup trajectories but collect their own online data. Table~\ref{tab:bcablation} therefore reflects both the objective and the experience each policy collects. Fixed BC uses unit multipliers throughout training. Critic weighting starts online for eligible agent corrections (Eq.~\ref{eq:teacher-weight}). Both GSBR variants use the same support coefficient and valid-action normalization. We identify teacher actions from the original controller metadata. Teacher-dependent action differences receive the same multiplier as the corresponding BC targets.

With fixed BC, adding GSBR raises teacher-free successes from 42/50 to 46/50 on wire assembly and from 45/50 to 47/50 on peg insertion. Keeping GSBR and applying critic weighting yields 49/50 and 50/50, respectively, a further gain of three successes per task (6 percentage points). On each task, the weighted row, full PARIS (Table~\ref{tab:integration}) and learned requests (Table~\ref{tab:requestpolicy}) share the same final checkpoint and the same 50 trials.

\subsection{Request-policy comparison}
\input{tables/request_policy}
\input{figures/intervention_training}
Request timing changes the data each student collects, so we train separate students. The random rule makes one Bernoulli draw per episode ($p=0.5$) to decide whether to request help at an eligible critical stage.

Compared with the random rule, learned requests reduce training correction sessions from 137 to 63 on wire assembly (54.0\%) and from 128 to 24 on peg insertion (81.3\%). Teacher-free successes rise from 46 to 49 and from 48 to 50, respectively (Table~\ref{tab:requestpolicy}).

With the learned rule, most correction sessions occur early in online training. During the first 30k online updates (20k--50k cumulative), the teacher handles 52/63 wire sessions (82.5\%) and 20/24 peg sessions (83.3\%). Across four 15k-update intervals, sessions fall from 32 to 3 on wire assembly and from 14 to 1 on peg insertion (Fig.~\ref{fig:intervention-training}). These counts reflect joint adaptation of the student and request head. A session can involve up to 30 model calls on these tasks, so counts alone cannot quantify token or time savings (Appendix~\ref{app:tokens}).

\subsection{Teacher context and memory refinement}
We hold teacher weights and the RLT checkpoint fixed. For each task, we sample 30 critical-stage states that require correction. We apply the same sampling rule separately to each condition. Within a condition, we keep one memory version for all 30 attempts and allow up to 30 model requests per intervention. An intervention succeeds if the critical stage is complete at handback or if RLT completes it afterward.

All conditions retain task instructions, coordinate conventions and within-session history. Without demonstration references or accumulated experience, 8/30 interventions succeed on wire assembly and 11/30 on simulated peg insertion (Table~\ref{tab:memorycontrol}). Adding demonstration references raises these counts to 16/30 and 23/30. We then retain the same references and add reviewed lessons and supporting evidence from earlier interventions. Success rises to 29/30 and 30/30, respectively. These attempts begin in the critical stage and are separate from the 50 full-task trials per method and task. They measure recovery with a fixed student and cannot isolate how memory affects student learning.

\suppressfloats[t]
\input{tables/teacher_memory}

\makeatletter
\if@firstcolumn\newpage\fi
\makeatother
\subsection{Deployment and human involvement}
Human operators mark phase boundaries during warmup and score episode outcomes throughout training. When Astra releases control, an operator decides whether the robot can resume from the observed state. At deployment, the phase classifier automatically routes control between the VLA and RLT. The robot runs without teacher inference, memory retrieval, critics or the request head.

%% file: tables/main_comparison.tex
\begin{table*}[t]
\centering
\caption{\textbf{Main task comparison.} Each method--task pair uses one final checkpoint and 50 test attempts. Tests start from the full-task initial state with teacher inference disabled; cells report successes/50.}
\label{tab:integration}
\small
\setlength{\tabcolsep}{5pt}
\renewcommand{\arraystretch}{1.12}
\begin{tabularx}{\textwidth}{@{}>{\raggedright\arraybackslash}p{0.28\textwidth}*{5}{>{\centering\arraybackslash}X}@{}}
\toprule
Method / training corrections & \mbox{Wire assembly} & \mbox{Optical module} & Ethernet & Plug & \mbox{Peg (sim.)}\\
\midrule
$\pi_{0.5}$ base (task-finetuned) & 36/50 & 17/50 & 45/50 & 46/50 & 39/50\\
GSBR, no corrections & 39/50 & 14/50 & 47/50 & \textbf{50/50} & 42/50\\
GSBR, human corrections & \textbf{50/50} & \textbf{49/50} & \textbf{50/50} & \textbf{50/50} & \textbf{50/50}\\
PARIS, full system & 49/50 & 48/50 & \textbf{50/50} & \textbf{50/50} & \textbf{50/50}\\
\bottomrule
\end{tabularx}
\par\smallskip\raggedright
GSBR denotes our RLT-based $\pi_{0.5}$ adaptation with geometric support regularization. Bold marks column maxima, including ties.
\end{table*}

%% file: tables/bc_ablation.tex
\begin{table}[t]
\centering
\caption{\textbf{BC-objective ablation on two tasks.} All use RLT with teacher BC. $\checkmark$ means enabled and $\times$ disabled. Students share initial weights and warmup trajectories. Each collects its own online data. Cells report teacher-disabled successes/50.}
\label{tab:bcablation}
\small
\setlength{\tabcolsep}{3pt}
\renewcommand{\arraystretch}{1.10}
\begin{tabularx}{\columnwidth}{@{}>{\centering\arraybackslash}Xccc@{}}
\toprule
GSBR & Critic-weighted BC & Wire assembly & Peg (sim.)\\
\midrule
$\times$ & $\times$ & 42/50 & 45/50\\
$\checkmark$ & $\times$ & 46/50 & 47/50\\
$\checkmark$ & $\checkmark$ & \textbf{49/50} & \textbf{50/50}\\
\bottomrule
\end{tabularx}
\end{table}

%% file: tables/request_policy.tex
\begin{table}[t]
\centering
\caption{\textbf{Request-rule comparison.} The random rule draws once per episode ($p=0.5$). Both rules allow requests only in critical stages. We report teacher-free successes per 50 tests and correction sessions during training.}
\label{tab:requestpolicy}
\small
\setlength{\tabcolsep}{3pt}
\begin{tabularx}{\columnwidth}{@{}>{\raggedright\arraybackslash}Xrrrr@{}}
\toprule
Request rule & \multicolumn{2}{c}{Wire assembly} & \multicolumn{2}{c}{Peg (sim.)}\\
\cmidrule(lr){2-3}\cmidrule(lr){4-5}
 & Success & Sessions & Success & Sessions\\
\midrule
Random ($p=0.5$) & 46/50 & 137 & 48/50 & 128\\
Learned on demand & \textbf{49/50} & \textbf{63} & \textbf{50/50} & \textbf{24}\\
\bottomrule
\end{tabularx}
\end{table}

%% file: figures/intervention_training.tex
\begin{figure}[t]
\centering
\includegraphics[width=\columnwidth]{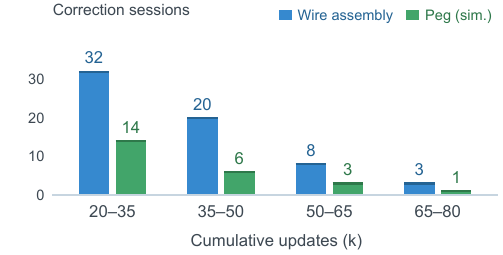}
\caption{\textbf{Teacher interventions over training.} Sessions per 15k updates after the 20k-update warmup; the axis counts cumulative optimization updates. Wire assembly and peg totals are 63 and 24, matching Table~\ref{tab:requestpolicy}.}
\label{fig:intervention-training}
\end{figure}

%% file: tables/teacher_memory.tex
\begin{table}[t]
\centering
\caption{\textbf{Task-memory ablation.} Intervention successes/30 with fixed teacher and RLT weights. Task instructions and coordinate conventions are retained. Accumulated experience comprises lessons and supporting evidence. Success means stage completion at handback or by RLT afterward.}
\label{tab:memorycontrol}
\small
\setlength{\tabcolsep}{3pt}
\renewcommand{\arraystretch}{1.2}
\begin{tabularx}{\columnwidth}{@{}>{\raggedright\arraybackslash}Xccc@{}}
\toprule
Prior experience & \mbox{Demo references} & Wire assembly & Peg (sim.)\\
\midrule
None & $\times$ & 8/30 & 11/30\\
None & $\checkmark$ & 16/30 & 23/30\\
Refined & $\checkmark$ & \textbf{29/30} & \textbf{30/30}\\
\bottomrule
\end{tabularx}
\end{table}

%% file: sections/05_conclusion.tex
\section{Conclusion and Limitations}
\label{sec:discussion}
PARIS lets the student request help during precision-critical stages of online training. RLT learns from the actions the robot executes. The critic weights imitation of teacher corrections, while VLA support regularization constrains autonomous actions. Reviewed lessons and execution evidence guide later interventions without changing the teacher's weights.

With the teacher disabled, PARIS completes 247/250 trials (98.8\%) across four physical tasks and simulated peg insertion. This is 22.0 percentage points above GSBR without corrections and 25.6 points above the task-finetuned VLA. On wire assembly and simulated peg insertion, learned requests yield fewer correction sessions and higher teacher-free success than random requests. With GSBR, critic-weighted BC yields three more successes per task than fixed BC. At a fixed student checkpoint, adding reviewed lessons and evidence to the demonstration references increases intervention success on both tasks.

\paragraph{Limitations.}
Waiting for teacher inference slows online training. Humans still label phases, score outcomes and decide whether to continue after handback. Critic weighting relies on learned values and cannot certify correction quality. We evaluate one checkpoint per method and task. Assessing robustness requires independent training runs and a broader range of tasks and initial states.

\paragraph{Code availability.}
We will release the PARIS code upon acceptance.

%% file: sections/06_llm_usage.tex
\section*{LLM Usage Statement}
The authors take full responsibility for all submitted content, regardless of any LLM or AI-tool use. OpenAI (ChatGPT/GPT, including Codex) and Anthropic (Claude) were used to obtain reviewer-style feedback on the manuscript or major parts of it. AI tools supported writing and editing, related-work retrieval and citation organization, code review and refinement, experimental-design and analysis suggestions, and refinement of research ideas, claims and conclusions. This support included drafting revised passages and restructuring author-provided material. Codex also modified vector diagrams and plotting code and performed multi-step LaTeX compilation and layout checks. Gemini provided feedback on earlier method and figure drafts.

Separately, the research system uses a fixed multimodal teacher agent to autonomously generate corrective commands and task-specific experience during training. Commands become training data only after execution with aligned observations; outcome labels are supplied by human judgments. This agentic data collection is distinct from the use of AI tools to prepare the manuscript. The research team supplied the reported experimental measurements and hardware specifications.

%% file: sections/appendix.tex
\twocolumn[{
\begin{minipage}{\textwidth}
\centering
{\Large\bfseries Supplementary Material\par}
\vspace{9pt}
\captionsetup{hypcap=false}
\centering
\begin{tabular*}{\linewidth}{@{}c@{\extracolsep{\fill}}cc@{}}
\includegraphics[width=.324\textwidth]{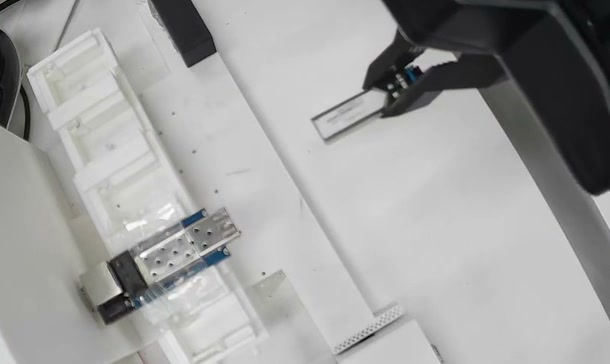}&
\includegraphics[width=.324\textwidth]{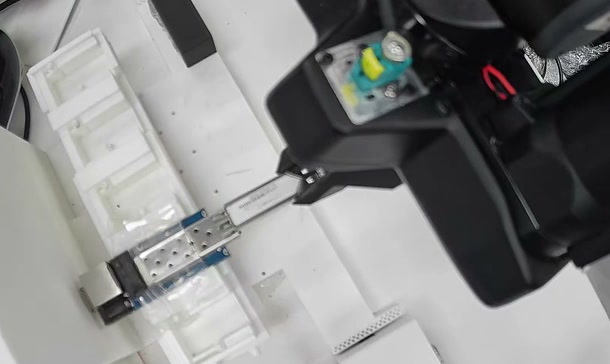}&
\includegraphics[width=.324\textwidth]{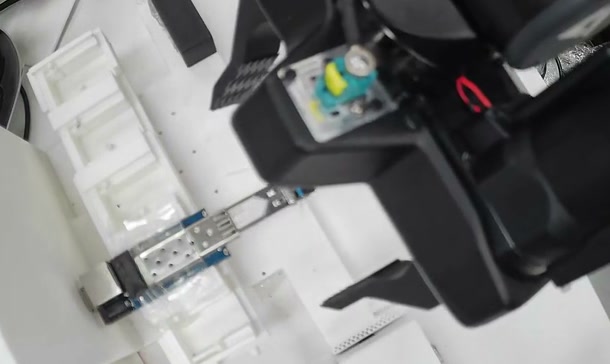}\\[-1pt]
\small (a) VLA at 00:09.5 & \small (b) Astra at 02:19.7 & \small (c) VLA at 06:27.0
\end{tabular*}
\captionof{figure}{\textbf{Optical-module insertion during assisted training.} The gripper holds the module clear of the socket in (a). During Astra's correction, the tip reaches the socket opening in (b). After local control resumes, the jaws open and the module remains in the fixture in (c). Times are minutes and seconds from the start of the original recording.}
\label{fig:optical}\par\vspace{10pt}
\end{minipage}
}]

\section{Teacher and Robot Interface}
\label{app:interface}
During online training, Astra can take control when the student needs help in a precision-critical stage. At each decision, Astra receives the current observations, the student's proposed actions, the history of the intervention so far ($h_t$), and the task memory $M_e=(K,L_e,E_e)$. The prepared context $K$ contains the task goal, coordinate conventions, alignment and recovery guidance, and demonstrations with images and example motions. Training starts with $M_0=(K,\emptyset,\emptyset)$. Between episodes we add lessons $L_e$ and supporting evidence $E_e$ from earlier interventions.

\subsection{Takeover and handback}
In the optical-module episode in Fig.~\ref{fig:optical}, RLT controls the approach immediately before Astra takes over. RLT resumes after handback, and VLA opens the gripper once the robot returns to routine motion.

During warmup, a human marks when the robot enters and leaves the critical stage. We use these boundaries to train the phase classifier that routes routine motion to VLA and critical-stage motion to RLT. A separate request head can call the frozen \texttt{gpt6-astra} teacher during online training when the classifier predicts a critical stage. Once Astra takes over, it retains control until it requests handback, even if the phase prediction changes.

The controllers share a calibrated action frame, units, motion limits and robot adapter. The robot executes commands at 30~Hz. Each slot in an RLT action chunk specifies a 3D translation increment and a 6D rotation representation. The frozen VLA controls the gripper during RLT execution. The adapter uses the measured robot pose for action conversion and checks observation consistency and motion limits before execution. Converting image offsets to metric displacements requires calibration.

\begin{table}[!t]
\centering
\caption{\textbf{Fields recorded during execution.}}
\label{tab:record}
\small
\setlength{\tabcolsep}{4pt}
\renewcommand{\arraystretch}{1.10}
\begin{tabularx}{\linewidth}{@{}l>{\raggedright\arraybackslash}X@{}}
\toprule
Field & Meaning\\
\midrule
Episode / step & Run, decision and executed-step identifiers\\
Observations & Frames before and after actual motion\\
Source & Original controller label (VLA, RLT, human or agent)\\
Request / reply & Distinct times and observation versions\\
Action & Command or chunk prefix actually executed\\
Reference & VLA proposal at the replay anchor\\
Outcome & Task score, local recovery and unknown labels separately\\
Boundary & Takeover, handback, phase change, termination\\
Memory & Context version used during that teacher session\\
\bottomrule
\end{tabularx}
\end{table}

Only one controller issues motion commands at a time. When Astra takes over, the executor cancels pending student plans and holds the gripper at its measured opening. The~robot waits while Astra selects a correction. The executor rejects stale replies. After executing a chunk, it returns a fresh observation, the measured state and execution feedback. The log records time spent waiting. Table~\ref{tab:record} summarizes the recorded fields. Only executed commands with aligned observations before and after motion can enter replay.

When Astra requests handback, a human decides whether to continue or end the episode. On continuation, the local policy takes a fresh observation and computes a new reference and action. The executor discards any unused teacher suggestions. We record handback, local recovery, critical-stage completion and full-task success separately.

\subsection{Student networks}
The actor projects the frozen VLA features and the flattened VLA reference chunk, then predicts a fixed-length action chunk with an MLP. Both the actor and critic omit absolute proprioception. The student has no learned history encoder. Intervention history and task memory are available only to the teacher, and the actor receives neither source labels nor future outcomes.

The critic takes frozen features and a candidate action window. Only the actor receives the VLA reference as a separate input. We use ten independent Q heads, taking their minimum for the TD target and their mean for the actor loss.

At each learner step, we sample $B=128$ replay windows and update the critic once. Every second learner step, we also update the actor on the same batch. After each actor update, we apply Polyak averaging to both target networks, with weight $0.005$ on the updated online parameters and $0.995$ on the previous target parameters. The actor and critic each use Adam with a constant learning rate of $10^{-4}$ and $\epsilon=10^{-8}$ throughout warmup and online training. The request head has its own parameters and optimizer.

\section{Critical-Stage Replay}
\label{app:replay}
\subsection{Building replay windows}
The X3 replay client retains contiguous critical-stage transitions from the student, human and teacher. A segment can span a handover if the observations are contiguous. Routine motion and gaps in the observations end a segment. We discard empty traces and omit older external-recovery episodes whose recording format lacks aligned observations.

We sample uniformly from replay across all control sources. Windows slide over executed actions and can span more than one proposed chunk. If only a prefix of a chunk ran, only that prefix enters the trace. Each window uses frozen features from its first and last observed states and the VLA reference stored at its start.

If the adapter verifies continuity across a marked inference hold, it can use the observation after the hold as the preceding action's next observation. The raw observations remain in the log. A hold adds zero action steps and zero reward. Discounting follows executed steps. Windows stop at observation gaps, routine intervals and episode boundaries.

\subsection{Window length and TD target}
We use windows of $H=10$ executed steps and a stride of two. We discard incomplete nonterminal tails. At a terminal boundary, we keep a tail of $k<H$ steps by repeating its last action and source label, padding the rewards with zeros and storing $k$ in \texttt{valid\_steps}.

The critic sees the full normalized action tensor, including repeated terminal actions. It takes no duration or valid-length input. The behavioral losses use the length and source masks, so only real steps contribute imitation targets. With padded rewards $\tilde r_j$ and stored terminal flag $d$, each Q head regresses to the target in Eq.~\ref{eq:task-target},
\[
 y_Q=\sum_{j=0}^{H-1}\gamma^j\tilde r_j
       +(1-d)\gamma^H\min_i Q^-_i(\xi',\pi^-_\theta(x')).
\]
The target RLT actor supplies the next action. We use $\gamma=0.99$ per executed step. Every nonterminal window contains $H$ real steps. For a padded terminal window, $d=1$ removes the bootstrap term.

\subsection{Assigning the terminal reward}
A human scores the full task at episode end. Success earns 1, failure earns 0, and all intermediate rewards are zero. Leaving a critical stage ends the replay segment, but the human may judge the task outcome later, after routine motion. If the scored tail falls outside replay, the adapter can assign the episode outcome to the last retained real step. If needed, it marks the final uploaded window terminal so that the episode score enters training.

The critic thus estimates return over retained critical-stage actions. Its target omits the intervening routine steps and elapsed waiting time and uses RLT for bootstrapping. We evaluate local recovery and full-task success separately.

\section{Training the Request Head}
\label{app:request}
At an autonomous execution step $t$, the request head predicts whether an eligible corrective takeover or failure is approaching. If the first eligible event occurs at step $E$, we label the anchor positive when $30<E-t\leq 90$. The last 30 steps before the event are negative examples for starting a request. This label describes timing and carries no judgment about whether the robot can still recover.

We exclude human-controlled anchors, incomplete future windows, ambiguous events and automatically triggered takeover boundaries. For its own update, the request head starts with the shared uniform replay batch of size $B$. It then considers the latest 2,000 replay-journal records and draws $\max(1,\lfloor B/3\rfloor)$ additional anchors uniformly with replacement from the eligible training examples in that window. If none qualify, it uses the base batch alone. We exclude invalid labels and held-out episodes from the training loss. Only the request head sees the extra samples.

We train with binary cross-entropy and set the positive-class weight to $N_-/N_+$, the ratio of negative to positive eligible training anchors. We multiply each sample's loss by an event weight and a recency weight. The event weight is $0.5$ for labels derived from human rescue and $1$ for failure-derived labels and ordinary negatives. A sample $a$ replay-journal records old receives a recency weight of $\max(0.05,2^{-a/2000})$.

For wire assembly and simulated peg insertion, we calibrate each learned request head separately on held-out episodes. We choose a threshold that at most 5\% of eligible negative anchors meet or exceed. The denominator counts anchors within episodes. At runtime, only a fresh prediction from an eligible state in the active episode can trigger a request.

\section{Critic Weighting of Teacher Corrections}
\subsection{Identifying teacher actions}
Behavioral cloning (BC) uses action MSE on slots labeled \texttt{HUMAN} or \texttt{MIXED}, together with a loss on differences between successive actions. The replay format assigns both human and agent corrections to this training channel. We use the original controller metadata to identify Astra's actions. Human demonstrations and corrections retain their usual supervision.

\subsection{Computing the BC weight}
At the same observed state, we score the executed teacher chunk and the current student's chunk with the mean of the target Q heads. Both chunks use the same normalized action coordinates and horizon $H$. Their value difference (teacher minus student) gives $\widehat A_t^T$. With unit terminal rewards, Eq.~\ref{eq:teacher-weight} gives
\[
 u_t=0.5+\sigma(\widehat A_t^T/0.1),
\]
where $\sigma$ is the logistic sigmoid. We detach the score and the comparison action during the BC update. A positive advantage increases the weight, a zero advantage gives $u_t=1$, and a negative advantage reduces it. The multiplier stays in $(0.5,1.5)$. If the critic overestimates the student's value, a useful correction can receive too little weight.

During warmup, the BC coefficient is $10.0$ and all windows have unit weight. Online training starts with a base coefficient of $5.0$. We apply the adaptive multiplier from the start of online training to complete windows containing only agent actions, giving an effective coefficient $5u_t\in(2.5,7.5)$. Mixed-source and terminal-padded windows keep unit weight. Human action BC follows the same base schedule. For records of unknown provenance, the source-handling rule either retains fixed supervision or excludes the record.

Agent-dependent action-difference terms, including relevant pairs at a source boundary, use the same detached window weight and retain their own loss coefficient. Human and autonomous-only terms keep their original weights across the BC comparisons.

\subsection{GSBR on autonomous actions}
For geometric support behavior regularization (GSBR)~\cite{xu2026gsbr}, we sample eight reference chunks from the frozen VLA. We compute normalized RMS distances over the valid autonomous slots and select the closest whole reference chunk. The support radius is the 95th percentile of the references' nearest-neighbor distances. A window with no valid autonomous slots contributes zero to GSBR.

In the reference GSBR objective, intervention MSE and autonomous GSBR share a BC coefficient and a denominator. We separate their contributions so that GSBR has coefficient $5.0$ during both warmup and online training. Both GSBR conditions use the same uniform replay-sampling rule and normalize the loss by the number of valid actions. Within each batch, each window contributes to GSBR in proportion to its number of valid autonomous slots. The adaptive weight scales only the agent-dependent terms in the numerators.

\section{Updating and Evaluating Task Memory}
Every three completed training episodes, we review the latest three episodes in which an intervention occurred. The review uses their human-scored outcomes, measured states before and after motion, executed commands, action references, controller and policy versions, teacher decisions, execution receipts and selected images. We use the evidence available at review time to revise the lessons $L_e$ and their supporting evidence $E_e$. The prepared context $K$ stays fixed.

Each lesson has an identifier, a title and a task. The review cites the episode and steps that support it, distinguishes observations from hypotheses and records confidence. We keep the author, timestamp and previous text of each revision.

To start a new Astra session, the selector retrieves lessons for the current task and any task-independent lessons. It ranks human-authored guidance first and uses recency as the next criterion. By default it retrieves up to eight entries within 6,000 characters, with up to two recent evidence references per entry. The teacher receives $K$ separately. It uses the same memory version throughout the session as its interaction history $h_t$ grows.

\begin{figure*}[t]
\centering
\small
\setlength{\tabcolsep}{0pt}
\begin{tabular}{@{}m{.162\textwidth}m{.834\textwidth}@{}}
&\makebox[.2085\textwidth]{Grasp}\makebox[.2085\textwidth]{Approach}\makebox[.2085\textwidth]{Alignment}\makebox[.2085\textwidth]{Insertion}\\[2pt]
\shortstack[l]{Wire\\assembly}&\includegraphics[width=\linewidth]{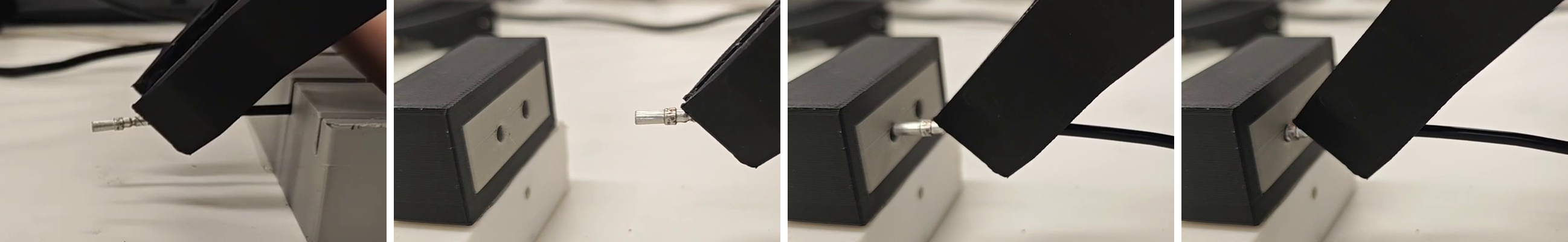}\\[2pt]
\shortstack[l]{Optical-module\\insertion}&\includegraphics[width=\linewidth]{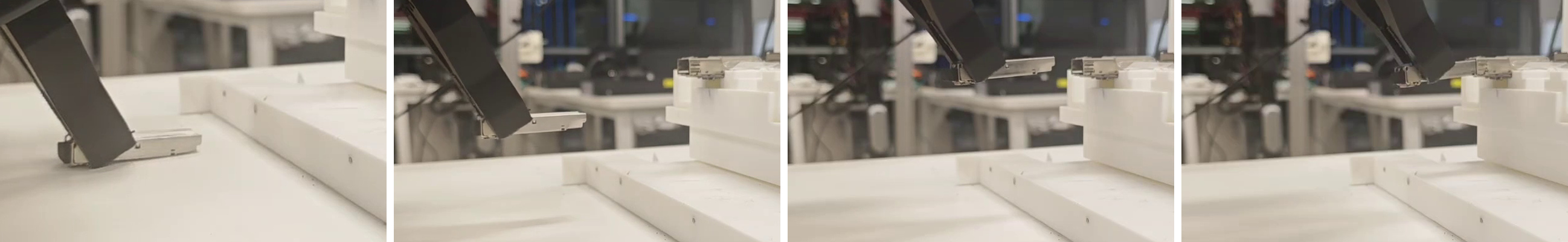}\\[2pt]
\shortstack[l]{Ethernet\\connection}&\includegraphics[width=\linewidth]{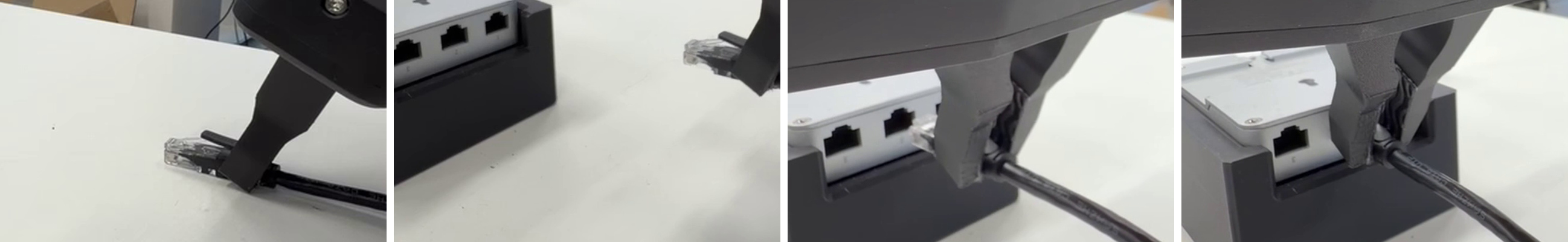}\\[2pt]
\shortstack[l]{Two-pin plug\\insertion}&\includegraphics[width=\linewidth]{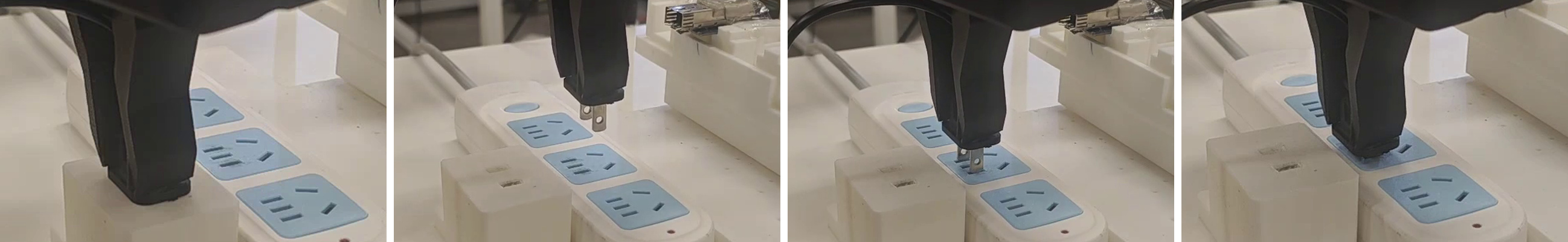}\\[2pt]
\shortstack[l]{Peg insertion\\(simulation)}&\includegraphics[width=\linewidth]{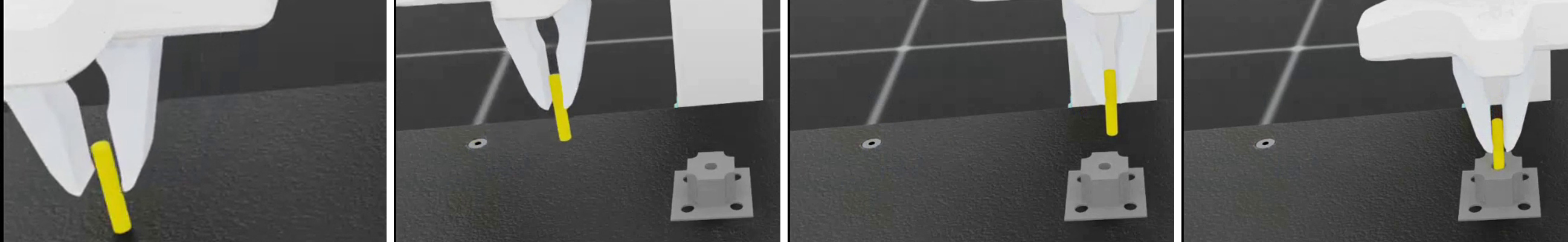}
\end{tabular}
\caption{\textbf{Stages of the five insertion tasks.} Each row follows one recording from grasp to insertion. In the two-pin plug sequence, the jaws close around the plug on its support. The gripper carries it to the power strip, aligns both pins with the socket and still holds the plug once it is fully seated.}
\label{fig:stages}
\end{figure*}

\paragraph{Memory comparison.}
We hold the teacher weights and RLT checkpoint fixed and vary the context available to Astra. All three conditions include the task instructions, coordinate conventions and within-session history. The first uses neither demonstration references nor accumulated experience. The second adds demonstration references to $K$. The third keeps those references and adds reviewed lessons and their evidence.

For each task, we sample critical-stage states requiring correction separately for each condition using the same rule. Each condition uses one memory version for all 30 attempts, with at most 30 model requests per intervention. We count an attempt as successful if the critical stage is complete at handback or RLT completes it afterward. This measures recovery under each teacher context with the student held fixed.

\section{Training and Evaluation}
Figure~\ref{fig:stages} shows the wire terminal approaching a small hole, the optical module aligning with its slot and the RJ45 plug aligning with the port on the right. The two-pin plug and simulated peg approach their targets vertically.

\subsection{Hardware and training schedule}
We fine-tune pretrained $\pi_{0.5}$ on 200--600 demonstration trajectories per task using eight NVIDIA A800 GPUs with 80~GB each. Each task-specific policy serves both as the VLA baseline and as the frozen backbone for RLT. Online training uses two 24~GB NVIDIA GeForce RTX~4090 GPUs. One runs VLA/RLT inference and updates the actor and critic. The other runs a frozen VLA replica to extract replay features and generate GSBR references asynchronously.

We collect 5,000 warmup transitions and run 20,000 warmup optimization updates. Online training runs for up to 60,000 additional updates (80,000 in total). We count optimization updates separately from robot actions and teacher calls. Training stops early if a teacher-disabled check reaches 100\% success. We take the checkpoint at training termination and freeze it before the final tests. Final attempts are held out from training, memory updates and checkpoint selection.

\subsection{Teacher-free task tests}
The physical tasks use a wrist camera and a fixed-view camera. We run simulated peg insertion in Isaac Lab. At the start of each test, we reset the task, place the workpiece at random and enable the controller. The attempt runs for up to 40~s, including any reapproaches. A human may stop an attempt early if it is judged unable to succeed. For wire assembly, optical-module insertion, Ethernet connection, two-pin plug insertion and simulated peg insertion, success requires full insertion into the corresponding slot within the time limit.

We test one final checkpoint per method and task on 50 attempts. Any human intervention immediately counts as a failure within those 50 attempts, as do timeouts and unsuccessful early stops. We count reset failures separately. The reported totals do not distinguish the causes of failure. Equal trial counts make the macro-average equal to the pooled rate. The totals do not measure variation across training runs.

\subsection{Training with human and agent corrections}
We train RLT under three conditions. One uses no corrections, one uses corrections from a human, and one uses corrections from Astra. The conditions share the VLA, initial RLT weights, observations, action interface, reward, trainable capacity and curriculum. The human and Astra conditions also use the same request rule, takeover-duration limits and handback procedure. Human operators mark warmup phase boundaries, score outcomes and decide whether execution can resume after handback. We test all trained students on the same teacher-free task distribution.

\subsection{BC and request-policy comparisons}
For each task in Table~\ref{tab:bcablation}, all three students start from the same initial weights and use the same warmup trajectories. Each student then collects its own trajectories for online updates. Table~\ref{tab:bcablation} therefore compares the resulting policies under each objective, including the effect of the data each policy collects. On both wire assembly and simulated peg insertion, the critic-weighted row in Table~\ref{tab:bcablation} uses the same final checkpoint and the same 50 teacher-disabled trials as the full-system row in Table~\ref{tab:integration} and the learned-request row in Table~\ref{tab:requestpolicy}.

We also train separate students with learned and random requests, since request timing determines which states each student visits and which corrections it receives. The random rule makes one Bernoulli draw ($p=0.5$) per episode to decide whether to request help at an eligible critical-stage state. On wire assembly and simulated peg insertion, each intervention allowed up to 30 teacher calls. At test time, the phase classifier routes control between VLA and RLT with Astra and the request rules disabled.

\subsection{Token usage during online training}
\label{app:tokens}
The learned-request runs on wire assembly and simulated peg insertion used 17.6 million Astra decision tokens in total. Across the four physical tasks, online training used 12.6 million for wire assembly, 29 million for optical-module insertion, 4.5 million for Ethernet connection and 3.6 million for two-pin plug insertion. Both summaries include wire assembly.

\makeatletter
\if@firstcolumn\newpage\fi
\makeatother
\noindent\begin{minipage}{\columnwidth}
\captionsetup{hypcap=false}
\centering
\includegraphics[width=\columnwidth]{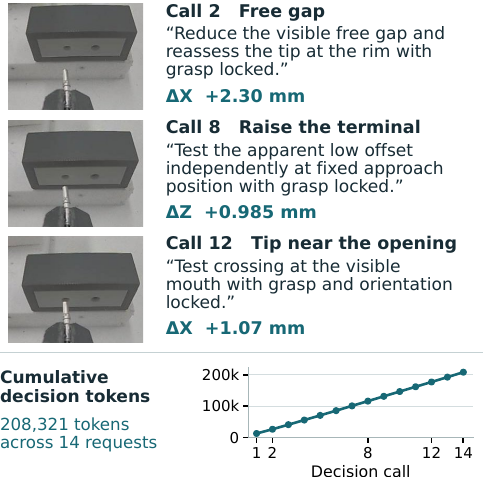}
\captionof{figure}{\textbf{Wire assembly, right-wrist view.} Each frame precedes its quoted decision and uses the same crop and scale. $\Delta$ denotes measured motion in the robot base frame. At call 8 the tip appeared below the left opening. Astra requested a 1~mm lift. The measured motion was $\Delta Z=+0.985$~mm and $\Delta X=-0.041$~mm. Call 12 tested entry. The trial failed. The curve sums 198,766 input and 9,555 output tokens.}
\label{fig:wire-tokens}
\end{minipage}\par

\paragraph{Single-session example.}
In a separate wire-assembly session (Fig.~\ref{fig:wire-tokens}), an operator initiated the takeover. Between two forward moves, the teacher lifted the terminal to check its alignment with the opening. The frames show calls 2, 8 and 12. The curve tracks all 14 calls, which used 208,321 tokens in total.

\section{Deployment and Code Availability}
At deployment, the robot runs the VLA checkpoint and readout, the RLT policy, the phase classifier and the executor. The deployed policy runs without teacher inference, memory retrieval, critics, replay or the request head.

We will release the PARIS code upon acceptance.

%% file: main.bbl
\begin{thebibliography}{48}
\providecommand{\natexlab}[1]{#1}
\providecommand{\url}[1]{\texttt{#1}}
\expandafter\ifx\csname urlstyle\endcsname\relax
  \providecommand{\doi}[1]{doi: #1}\else
  \providecommand{\doi}{doi: \begingroup \urlstyle{rm}\Url}\fi

\bibitem[Bahety et~al.(2026)Bahety, Peri, Ambatipudi, Xu, Nishimura, Itkina,
  and Martín-Martín]{bahety2026oopsierecover}
Arpit Bahety, Skand Peri, Sriniket Ambatipudi, Chen Xu, Haruki Nishimura, Masha
  Itkina, and Roberto Martín-Martín.
\newblock {OopsieRecover: Learning Transferable VLA Corrections from Semantic
  Interventions}.
\newblock \emph{arXiv preprint arXiv:2611.08462v1}, 2026.

\bibitem[Black et~al.(2024)Black, Brown, Driess, Esmail, Equi, Finn, Fusai,
  Groom, Hausman, Ichter, Jakubczak, Jones, Ke, Levine, Li-Bell, Mothukuri,
  Nair, Pertsch, Shi, Tanner, Vuong, Walling, Wang, and
  Zhilinsky]{black2024pi0}
Kevin Black, Noah Brown, Danny Driess, Adnan Esmail, Michael Equi, Chelsea
  Finn, Niccolo Fusai, Lachy Groom, Karol Hausman, Brian Ichter, Szymon
  Jakubczak, Tim Jones, Liyiming Ke, Sergey Levine, Adrian Li-Bell, Mohith
  Mothukuri, Suraj Nair, Karl Pertsch, Lucy~Xiaoyang Shi, James Tanner, Quan
  Vuong, Anna Walling, Haohuan Wang, and Ury Zhilinsky.
\newblock {$\pi_0$: A Vision-Language-Action Flow Model for General Robot
  Control}.
\newblock \emph{arXiv preprint arXiv:2410.24164}, 2024.

\bibitem[Ceder et~al.(2026)Ceder, Freitag, and
  {\r{A}}kesson]{ceder2026teachingtree}
Kristian Ceder, Kilian Freitag, and Knut {\r{A}}kesson.
\newblock {Teaching a Tree to Recover: Online Distillation of an LLM Supervisor
  with Counterfactual Replay}.
\newblock \emph{arXiv preprint arXiv:2610.39775v1}, 2026.

\bibitem[Chen et~al.(2026)Chen, Bagherieh, Balaji, Gonzalez, Heravi, Islam, Li,
  Regli, Ren, \v{S}vec, Yoon, M\"{u}ller, and Koltun]{chen2026amp}
Chen Chen, Omid Bagherieh, Naveen Nikamanth~Appiah Balaji, Jesse~T. Gonzalez,
  Negin Heravi, Fahad Islam, Xueting Li, Jean-Baptiste Regli, Kejia Ren, Petr
  \v{S}vec, David~J. Yoon, Matthias M\"{u}ller, and Vladlen Koltun.
\newblock {On Agentic Manipulation Policies}.
\newblock \emph{arXiv preprint arXiv:2611.09892v1}, 2026.

\bibitem[Cheng et~al.(2024)Cheng, Li, Xu, Zhang, Zhou, and Liu]{r3v2024}
Kanzhi Cheng, Yantao Li, Fangzhi Xu, Jianbing Zhang, Hao Zhou, and Yang Liu.
\newblock {Vision-Language Models Can Self-Improve Reasoning via Reflection}.
\newblock \emph{arXiv preprint arXiv:2411.00855v1}, 2024.

\bibitem[Deng et~al.(2026)Deng, Gao, Lin, Liu, Wu, and
  Wang]{deng2026uniintervene}
Haoyuan Deng, Yitong Gao, Yudong Lin, Haichao Liu, Zhenyu Wu, and Ziwei Wang.
\newblock {UniIntervene: Agentic Intervention for Efficient Real-World
  Reinforcement Learning}.
\newblock \emph{arXiv preprint arXiv:2606.12372}, 2026.

\bibitem[Fang et~al.(2026)Fang, Li, Tong, Liu, and Chalvatzaki]{fang2026find}
Yuan Fang, Zechu Li, Haolei Tong, Puze Liu, and Georgia Chalvatzaki.
\newblock {Find Something You Can't Do: Agentic Real-World Reinforcement
  Learning for Self-Improving VLA Models}.
\newblock \emph{arXiv preprint arXiv:2609.32069v2}, 2026.

\bibitem[Huang et~al.(2026)Huang, Liu, Gao, Tang, Cen, Dan, Wang, Li, Wang, and
  Zhang]{huang2026erlt}
Dehao Huang, Jianbang Liu, Jianpan Gao, Chao Tang, Zilang Cen, Zedong Dan,
  Jiaheng Wang, Tingguang Li, Yue Wang, and Hong Zhang.
\newblock {eRLT: Efficient VLA Reinforcement Learning via Action-Relevant Token
  Routing}.
\newblock \emph{arXiv preprint arXiv:2610.00913v2}, 2026.

\bibitem[Jia et~al.(2026)Jia, Lin, Zhang, Zhang, Liu, and Jiang]{jia2026agp}
Mengzhao Jia, Yang Lin, Xixin Zhang, Zhihan Zhang, Xiaobai Liu, and Meng Jiang.
\newblock {Agent as Policy for Robotic Manipulation}.
\newblock \emph{arXiv preprint arXiv:2609.12541v3}, 2026.

\bibitem[Jiang et~al.(2026)Jiang, Xie, Ji, Yu, Zhou, Chen, Gao, Xie, Xu, Gao,
  Wang, Li, Zhao, and Yu]{jiang2026repair}
Zhennan Jiang, Tingying Xie, Shilong Ji, Shu'ang Yu, Tianxing Zhou, Yuhui Chen,
  Jiahuan Gao, Kaizhi Xie, Yuanfan Xu, Feng Gao, Yu Wang, Haoran Li, Dongbin
  Zhao, and Chao Yu.
\newblock {Beyond Policy Patches: Distilling RL Specialists into
  Vision-Language-Action Policies}.
\newblock \emph{arXiv preprint arXiv:2611.02777v1}, 2026.

\bibitem[Kelly et~al.(2018)Kelly, Sidrane, Driggs-Campbell, and
  Kochenderfer]{kelly2018hgdagger}
Michael Kelly, Chelsea Sidrane, Katherine Driggs-Campbell, and Mykel~J.
  Kochenderfer.
\newblock {HG-DAgger: Interactive Imitation Learning with Human Experts}.
\newblock \emph{arXiv preprint arXiv:1810.02890}, 2018.

\bibitem[Kim et~al.(2024)Kim, Pertsch, Karamcheti, Xiao, Balakrishna, Nair,
  Rafailov, Foster, Lam, Sanketi, Vuong, Kollar, Burchfiel, Tedrake, Sadigh,
  Levine, Liang, and Finn]{kim2024openvla}
Moo~Jin Kim, Karl Pertsch, Siddharth Karamcheti, Ted Xiao, Ashwin Balakrishna,
  Suraj Nair, Rafael Rafailov, Ethan Foster, Grace Lam, Pannag Sanketi, Quan
  Vuong, Thomas Kollar, Benjamin Burchfiel, Russ Tedrake, Dorsa Sadigh, Sergey
  Levine, Percy Liang, and Chelsea Finn.
\newblock {OpenVLA: An Open-Source Vision-Language-Action Model}.
\newblock \emph{arXiv preprint arXiv:2406.09246}, 2024.

\bibitem[Lee et~al.(2026)Lee, Wagenmaker, Pertsch, Liang, Levine, and
  Finn]{lee2026roboreward}
Tony Lee, Andrew Wagenmaker, Karl Pertsch, Percy Liang, Sergey Levine, and
  Chelsea Finn.
\newblock {RoboReward: General-Purpose Vision-Language Reward Models for
  Robotics}.
\newblock \emph{arXiv preprint arXiv:2601.00675v2}, 2026.

\bibitem[Lin et~al.(2026)Lin, Deng, Yuan, Yang, Xue, and
  Wang]{lin2026uniintervenepp}
Yudong Lin, Haoyuan Deng, Zhuoxuan Yuan, Zaijia Yang, Yuanjiang Xue, and Ziwei
  Wang.
\newblock {UniIntervene++: An Adaptive Intervention Agent for Efficient
  Real-World Reinforcement Learning}.
\newblock \emph{arXiv preprint arXiv:2610.03620v1}, 2026.

\bibitem[Liu et~al.(2026)Liu, Cheng, Bjorck, Yu, Yin, Kautz, Fan, Zhu, and
  Liu]{liu2026recova}
Isabella Liu, An-Chieh Cheng, Johan Bjorck, Zhiding Yu, Hongxu Yin, Jan Kautz,
  Linxi Fan, Yuke Zhu, and Sifei Liu.
\newblock {Recova: Agent-Guided Failure Recovery for Autonomous Robotic
  Manipulation}.
\newblock \emph{arXiv preprint arXiv:2610.01178v1}, 2026.

\bibitem[Lu et~al.(2026)Lu, Liu, Hou, Sun, Han, Liu, and Zhao]{lu2026tilde}
Yuxiang Lu, Yantong Liu, Jinghua Hou, Xueli Sun, Ruihua Han, Zhe Liu, and
  Hengshuang Zhao.
\newblock {TILDE: Teacher-in-the-Loop Distillation from Embodied Foundation
  Models}.
\newblock \emph{arXiv preprint arXiv:2610.25376}, 2026.

\bibitem[Luo et~al.(2024{\natexlab{a}})Luo, Hu, Xu, Tan, Berg, Sharma, Schaal,
  Finn, Gupta, and Levine]{luo2024serl}
Jianlan Luo, Zheyuan Hu, Charles Xu, You~Liang Tan, Jacob Berg, Archit Sharma,
  Stefan Schaal, Chelsea Finn, Abhishek Gupta, and Sergey Levine.
\newblock {SERL: A Software Suite for Sample-Efficient Robotic Reinforcement
  Learning}.
\newblock \emph{arXiv preprint arXiv:2401.16013v4}, 2024{\natexlab{a}}.

\bibitem[Luo et~al.(2024{\natexlab{b}})Luo, Xu, Wu, and Levine]{luo2024hilserl}
Jianlan Luo, Charles Xu, Jeffrey Wu, and Sergey Levine.
\newblock {Precise and Dexterous Robotic Manipulation via Human-in-the-Loop
  Reinforcement Learning}.
\newblock \emph{arXiv preprint arXiv:2410.21845v3}, 2024{\natexlab{b}}.

\bibitem[{Physical Intelligence} et~al.(2025{\natexlab{a}}){Physical
  Intelligence}, Amin, Aniceto, Balakrishna, Black, Conley, Connors, Darpinian,
  Dhabalia, DiCarlo, Driess, Equi, Esmail, Fang, Finn, Glossop, Godden,
  Goryachev, Groom, Hancock, Hausman, Hussein, Ichter, Jakubczak, Jen, Jones,
  Katz, Ke, Kuchi, Lamb, LeBlanc, Levine, Li-Bell, Lu, Mano, Mothukuri, Nair,
  Pertsch, Ren, Sharma, Shi, Smith, Springenberg, Stachowicz, Stoeckle,
  Swerdlow, Tanner, Torne, Vuong, Walling, Wang, Williams, Yoo, Yu, Zhilinsky,
  and Zhou]{amin2025recap}
{Physical Intelligence}, Ali Amin, Raichelle Aniceto, Ashwin Balakrishna, Kevin
  Black, Ken Conley, Grace Connors, James Darpinian, Karan Dhabalia, Jared
  DiCarlo, Danny Driess, Michael Equi, Adnan Esmail, Yunhao Fang, Chelsea Finn,
  Catherine Glossop, Thomas Godden, Ivan Goryachev, Lachy Groom, Hunter
  Hancock, Karol Hausman, Gashon Hussein, Brian Ichter, Szymon Jakubczak, Rowan
  Jen, Tim Jones, Ben Katz, Liyiming Ke, Chandra Kuchi, Marinda Lamb, Devin
  LeBlanc, Sergey Levine, Adrian Li-Bell, Yao Lu, Vishnu Mano, Mohith
  Mothukuri, Suraj Nair, Karl Pertsch, Allen~Z. Ren, Charvi Sharma,
  Lucy~Xiaoyang Shi, Laura Smith, Jost~Tobias Springenberg, Kyle Stachowicz,
  Will Stoeckle, Alex Swerdlow, James Tanner, Marcel Torne, Quan Vuong, Anna
  Walling, Haohuan Wang, Blake Williams, Sukwon Yoo, Lili Yu, Ury Zhilinsky,
  and Zhiyuan Zhou.
\newblock {$\pi^{*}_{0.6}$: a VLA That Learns From Experience}.
\newblock \emph{arXiv preprint arXiv:2511.14759v2}, 2025{\natexlab{a}}.

\bibitem[{Physical Intelligence} et~al.(2025{\natexlab{b}}){Physical
  Intelligence}, Black, Brown, Darpinian, Dhabalia, Driess, Esmail, Equi, Finn,
  Fusai, Galliker, Ghosh, Groom, Hausman, Ichter, Jakubczak, Jones, Ke,
  LeBlanc, Levine, Li-Bell, Mothukuri, Nair, Pertsch, Ren, Shi, Smith,
  Springenberg, Stachowicz, Tanner, Vuong, Walke, Walling, Wang, Yu, and
  Zhilinsky]{physicalintelligence2025pi05}
{Physical Intelligence}, Kevin Black, Noah Brown, James Darpinian, Karan
  Dhabalia, Danny Driess, Adnan Esmail, Michael Equi, Chelsea Finn, Niccolo
  Fusai, Manuel~Y. Galliker, Dibya Ghosh, Lachy Groom, Karol Hausman, Brian
  Ichter, Szymon Jakubczak, Tim Jones, Liyiming Ke, Devin LeBlanc, Sergey
  Levine, Adrian Li-Bell, Mohith Mothukuri, Suraj Nair, Karl Pertsch, Allen~Z.
  Ren, Lucy~Xiaoyang Shi, Laura Smith, Jost~Tobias Springenberg, Kyle
  Stachowicz, James Tanner, Quan Vuong, Homer Walke, Anna Walling, Haohuan
  Wang, Lili Yu, and Ury Zhilinsky.
\newblock {$\pi_{0.5}$: a Vision-Language-Action Model with Open-World
  Generalization}.
\newblock \emph{arXiv preprint arXiv:2504.16054v1}, 2025{\natexlab{b}}.

\bibitem[Podolinsky et~al.(2026)Podolinsky, Yang, Little, Lu, Siva, Goudey,
  Bhatt, Scheutz, and Topcu]{podolinsky2026calibratedprobing}
Michal~P. Podolinsky, Yunhao Yang, Daniel Little, Hong Lu, Rohan Siva, Olin
  Goudey, Neel~P. Bhatt, Matthias Scheutz, and Ufuk Topcu.
\newblock {Failure Prediction and Classification in Vision-Language-Action
  Models Via Calibrated Latent Probing}.
\newblock \emph{arXiv preprint arXiv:2611.08425v1}, 2026.

\bibitem[Qin et~al.(2026)Qin, Lu, Wang, Zhang, Kang, Lee, Xu, Liang, Yang, and
  Zhao]{qin2026retvl}
Xinyao Qin, Junjie Lu, Kaixin Wang, Chuheng Zhang, Sinjae Kang, Kimin Lee, Min
  Xu, Bin Liang, Jun Yang, and Li Zhao.
\newblock {Beyond Monotonic Progress: Retry-Supervised Value Learning for Robot
  Imitation}.
\newblock \emph{arXiv preprint arXiv:2606.24633}, 2026.

\bibitem[Ross et~al.(2011)Ross, Gordon, and Bagnell]{ross2011dagger}
Stephane Ross, Geoffrey Gordon, and Drew Bagnell.
\newblock A reduction of imitation learning and structured prediction to
  no-regret online learning.
\newblock In \emph{Proceedings of the Fourteenth International Conference on
  Artificial Intelligence and Statistics}, pages 627--635. PMLR, 2011.

\bibitem[Shinn et~al.(2023)Shinn, Cassano, Berman, Gopinath, Narasimhan, and
  Yao]{shinn2023reflexion}
Noah Shinn, Federico Cassano, Edward Berman, Ashwin Gopinath, Karthik
  Narasimhan, and Shunyu Yao.
\newblock {Reflexion: Language Agents with Verbal Reinforcement Learning}.
\newblock \emph{arXiv preprint arXiv:2303.11366v4}, 2023.

\bibitem[Song et~al.(2026)Song, Liang, Fu, Wang, Yang, and
  Liu]{song2026embodiedrsi}
Python Song, Zhixuan Liang, Kelsey Fu, Mengdi Wang, Junfeng Yang, and Shilong
  Liu.
\newblock {EmbodiedRSI: Active Continual Robot Learning Through
  Hypothesis-Guided Co-Evolution}.
\newblock \emph{arXiv preprint arXiv:2610.10498v1}, 2026.

\bibitem[Su et~al.(2026{\natexlab{a}})Su, Zheng, Yan, Yi, Zhang, and
  Wang]{su2026astra}
Jiayi Su, Yixin Zheng, Mi Yan, Li Yi, Zhizheng Zhang, and He Wang.
\newblock {GPT 6 Astra} as an embodied policy.
\newblock \href{https://github.com/anonymous-report-421/GPT-as-Policy}{Technical report and code}, 2026{\natexlab{a}}.

\bibitem[Su et~al.(2026{\natexlab{b}})Su, Yang, Deng, Liang, Yeung, Wang, and
  Sun]{su2026parts}
Sichang Su, Benjamin Yang, Zhiyun Deng, Boyuan Liang, Yip~Fun Yeung, Zelin
  Wang, and Lingfeng Sun.
\newblock {From Pretraining to Proficiency: Real-World Subtask RL for
  Long-Horizon Manipulation with Minimal Human Intervention}.
\newblock \emph{arXiv preprint arXiv:2609.21788v2}, 2026{\natexlab{b}}.

\bibitem[Sun et~al.(2026)Sun, Li, Li, Liu, Wang, and Chen]{reskill2026}
Zheng Sun, Zhihao Li, Zhuo Li, Wenrui Liu, Xin Wang, and Fei Chen.
\newblock {ReSkill: Selective Self-Improvement for Robot Manipulation}.
\newblock \emph{arXiv preprint arXiv:2611.10510v1}, 2026.

\bibitem[Wagenmaker et~al.(2025)Wagenmaker, Nakamoto, Zhang, Park, Yagoub,
  Nagabandi, Gupta, and Levine]{wagenmaker2025dsrl}
Andrew Wagenmaker, Mitsuhiko Nakamoto, Yunchu Zhang, Seohong Park, Waleed
  Yagoub, Anusha Nagabandi, Abhishek Gupta, and Sergey Levine.
\newblock {Steering Your Diffusion Policy with Latent Space Reinforcement
  Learning}.
\newblock \emph{arXiv preprint arXiv:2506.15799v2}, 2025.

\bibitem[Wang et~al.(2024)Wang, Sun, Zhang, Xian, Biyik, Held, and
  Erickson]{wang2024rlvlmf}
Yufei Wang, Zhanyi Sun, Jesse Zhang, Zhou Xian, Erdem Biyik, David Held, and
  Zackory Erickson.
\newblock {RL-VLM-F: Reinforcement Learning from Vision Language Foundation
  Model Feedback}.
\newblock \emph{arXiv preprint arXiv:2402.03681v4}, 2024.

\bibitem[Xiao et~al.(2025)Xiao, Lin, Peng, Xue, He, Xie, Hu, Wu, Luo, Fan, Shi,
  and Zhu]{xiao2025pld}
Wenli Xiao, Haotian Lin, Andy Peng, Haoru Xue, Tairan He, Yuqi Xie, Fengyuan
  Hu, Jimmy Wu, Zhengyi Luo, Linxi~{``Jim''} Fan, Guanya Shi, and Yuke Zhu.
\newblock {Self-Improving Vision-Language-Action Models with Data Generation
  via Residual RL}.
\newblock \emph{arXiv preprint arXiv:2511.00091v1}, 2025.

\bibitem[Xiao et~al.(2026{\natexlab{a}})Xiao, Tang, Ge, Zhou, Mu, Zhang, and
  Ge]{xiao2026rove}
Wei Xiao, Weiliang Tang, Yuying Ge, Hui Zhou, Yao Mu, Li Zhang, and Yixiao Ge.
\newblock {ROVE: Unlocking Human Interventions for Humanoid Manipulation via
  Reinforcement Learning}.
\newblock \emph{arXiv preprint arXiv:2606.17011}, 2026{\natexlab{a}}.

\bibitem[Xiao et~al.(2026{\natexlab{b}})Xiao, Xie, Zhang, Lin, Fu, Xue, Lu,
  Yang, Dai, Wang, Wu, Wang, Sastry, Goldberg, Fan, Zhu, and
  Shi]{xiao2026enpire}
Wenli Xiao, Jia Xie, Tonghe Zhang, Haotian Lin, Letian~{``Max''} Fu, Haoru Xue,
  Jalen Lu, Yi Yang, Cunxi Dai, Zi Wang, Jimmy Wu, Guanzhi Wang, S.~Shankar
  Sastry, Ken Goldberg, Linxi~{``Jim''} Fan, Yuke Zhu, and Guanya Shi.
\newblock {ENPIRE: Agentic Robot Policy Self-Improvement in the Real World}.
\newblock \emph{arXiv preprint arXiv:2606.19980v2}, 2026{\natexlab{b}}.

\bibitem[Xu et~al.(2026{\natexlab{a}})Xu, Berg, Ke, and Levine]{xu2026gsbr}
Charles Xu, Jacob Berg, Liyiming Ke, and Sergey Levine.
\newblock {GSBR: Geometric Support Behavior Regularization for Online RL}.
\newblock \emph{arXiv preprint arXiv:2611.05295v1}, 2026{\natexlab{a}}.

\bibitem[Xu et~al.(2026{\natexlab{b}})Xu, Springenberg, Equi, Amin, Esmail,
  Levine, and Ke]{xu2026rlt}
Charles Xu, Jost~Tobias Springenberg, Michael Equi, Ali Amin, Adnan Esmail,
  Sergey Levine, and Liyiming Ke.
\newblock {RL Token: Bootstrapping Online RL with Vision-Language-Action
  Models}.
\newblock \emph{arXiv preprint arXiv:2604.23073v2}, 2026{\natexlab{b}}.

\bibitem[Yang et~al.(2026)Yang, Chen, Shao, Dong, Li, Wang, Fang, Wu, Wang,
  Man, Zhang, Cui, Liu, Lu, Ma, Ma, Sun, Yao, Dong, Zhao, Mu, Jiang, Deng,
  Zhou, Chen, Zhang, Yan, Yuan, You, Wang, Li, Xu, Cao, and
  Su]{yang2026compoundingrsi}
Yixuan Yang, Qiang Chen, Run Shao, Shuwei Dong, Wenhao Li, Yunpeng Wang, Wenhan
  Fang, Haomiao Wu, Xingyu Wang, Lichen Man, Rong Zhang, Xuezhi Cui, Yuan Liu,
  Bingyan Lu, Jiawei Ma, Xiaoyang Ma, Zhemin Sun, Zhuorui Yao, Yutong Dong,
  Yuxuan Zhao, Yichong Mu, Jiabao Jiang, Wenxuan Deng, Junling Zhou, Yi Chen,
  Deyu Zhang, Yiming Yan, Yige Yuan, Shan You, Fei Wang, Haifeng Li, Hongyan
  Xu, Yichao Cao, and Xiu Su.
\newblock {Compounding Physical RSI: Turning Execution Failure into Inherited
  Capability}.
\newblock \emph{arXiv preprint arXiv:2611.06654v1}, 2026.

\bibitem[Yao et~al.(2022)Yao, Zhao, Yu, Du, Shafran, Narasimhan, and
  Cao]{yao2022react}
Shunyu Yao, Jeffrey Zhao, Dian Yu, Nan Du, Izhak Shafran, Karthik Narasimhan,
  and Yuan Cao.
\newblock {ReAct: Synergizing Reasoning and Acting in Language Models}.
\newblock \emph{arXiv preprint arXiv:2210.03629}, 2022.

\bibitem[Yao et~al.(2026)Yao, Zou, Gao, Jiao, Wang, Ma, Zhang, and
  Shen]{simplevo2026}
Yifei Yao, Yude Zou, Xing Gao, Guanbo Jiao, Yukai Wang, Jianming Ma, Weinan
  Zhang, and Chunhua Shen.
\newblock {Review the Episodes, Refine the Lessons: Simple Memory Evolution for
  Embodied Agents}.
\newblock \emph{arXiv preprint arXiv:2611.11509v1}, 2026.

\bibitem[Yu et~al.(2026)Yu, Li, Li, Yan, Peng, Zhong, Xin, Yao, Tian, and
  Li]{yu2026robodoctor}
Heyang Yu, Haomin Li, Sihang Li, Jixin Yan, Shiyun Peng, Wanqi Zhong, Tianyu
  Xin, Yuan Yao, Xiaoyu Tian, and Yiming Li.
\newblock {RoboDoctor: Training-Free Recursive Self-Improvement for Robot
  Policies}.
\newblock \emph{arXiv preprint arXiv:2610.35604v1}, 2026.

\bibitem[Yuan et~al.(2026)Yuan, Yi, Xu, Wang, Chen, Zhang, Wang, and
  Yu]{yuan2026actionopd}
Huining Yuan, Xiangmin Yi, Zelai Xu, Zixu Wang, Xinlei Chen, Xiao-Ping Zhang,
  Yu Wang, and Chao Yu.
\newblock {ActionOPD: Distilling Decisions, Not Tokens}.
\newblock \emph{arXiv preprint arXiv:2610.19820v1}, 2026.

\bibitem[Zhang and An(2026)]{memory_clock2026}
Chubin Zhang and Bo An.
\newblock {Is Your Robot's Memory Just a Clock? Temporal Shortcuts in
  Memory-Augmented VLA Policies}.
\newblock \emph{arXiv preprint arXiv:2611.14488v1}, 2026.

\bibitem[Zhang et~al.(2026{\natexlab{a}})Zhang, Wang, Yu, Cai, Chow, Choy, Dou,
  Hua, Li, Liu, Wang, Wei, Yang, Yuan, Zhan, Zhang, Zheng, Li, Liu, Matusik,
  Tu, and Wang]{flexrsi2026}
Jingdong Zhang, Jionghao Wang, Zhengming Yu, Yancheng Cai, Wei Chow, Chris
  Choy, Zhiyang Dou, Hang Hua, Jiachen Li, Zhixuan Liu, Chen Wang, Songlin Wei,
  Siyuan Yang, Yu Yuan, Xiaohang Zhan, Yucheng Zhang, Shuhong Zheng, Xin Li,
  Lingjie Liu, Wojciech Matusik, Zhengzhong Tu, and Wenping Wang.
\newblock {Flex-RSI: Benchmarking Recursive Self-Improvement of Frontier
  Agents}.
\newblock \emph{arXiv preprint arXiv:2611.08946v1}, 2026{\natexlab{a}}.

\bibitem[Zhang et~al.(2026{\natexlab{b}})Zhang, Zhang, Song, Zhou, Song, and
  Wang]{zhang2026re0}
Jiawei Zhang, Xiangrong Zhang, Rui Song, Huanbin Zhou, Chengye Song, and
  Hongzhou Wang.
\newblock {RE-0: Verified Recursive Improvement of Embodied Code-as-Policy
  Agents through Local On-Policy Distillation}.
\newblock \emph{arXiv preprint arXiv:2609.32416v1}, 2026{\natexlab{b}}.

\makeatletter
\if@firstcolumn\newpage\fi
\makeatother
\bibitem[Zhang et~al.(2026{\natexlab{c}})Zhang, Liu, and
  Zhang]{zhang2026localrecovery}
Yuzhi Zhang, Xinyu Liu, and Yu Zhang.
\newblock {Recursive Self-Improvement of Visuomotor Policies through Local
  Recovery Supervision}.
\newblock \emph{arXiv preprint arXiv:2610.05151v1}, 2026{\natexlab{c}}.

\bibitem[Zhao et~al.(2026{\natexlab{a}})Zhao, Yan, Wan, Du, Chi, Mao, Wu, Yang,
  Li, Yang, Wu, Yan, Liu, Li, Ren, Shan, and Yao]{zhao2026bee}
Weihui Zhao, Xiaohan Yan, Zunian Wan, Xuan Du, Zhaozhan Chi, Jianbo Mao, Ruipu
  Wu, Rushuai Yang, Houlin Li, Shukai Yang, Jing Wu, Yuxiang Yan, Yongcheng
  Liu, Chuankang Li, Guanghui Ren, Wei Shan, and Maoqing Yao.
\newblock {BEE: Intervention-Adaptive Real-World Reinforcement Learning with
  Vision-Language-Action Models}.
\newblock \emph{arXiv preprint arXiv:2609.27450v1}, 2026{\natexlab{a}}.

\bibitem[Zhao et~al.(2025)Zhao, Jin, Jiang, Zhang, Wu, Ren, Xu, Che, Sun, Wu,
  Liu, and Tang]{zhao2025silri}
Yinuo Zhao, Huiqian Jin, Lechun Jiang, Xinyi Zhang, Kun Wu, Pei Ren, Zhiyuan
  Xu, Zhengping Che, Lei Sun, Dapeng Wu, Chi~Harold Liu, and Jian Tang.
\newblock {Real-world Reinforcement Learning from Suboptimal Interventions}.
\newblock \emph{arXiv preprint arXiv:2512.24288v1}, 2025.

\bibitem[Zhao et~al.(2026{\natexlab{b}})Zhao, Li, Zhang, Tao, Wang, Yue, Lv,
  Zhao, Chen, Liu, Huang, Luo, and Liu]{timelydagger2026}
Zhixuan Zhao, Peiyan Li, Enhao Zhang, Yueran Tao, Hao Wang, Chenghao Yue, Lei
  Lv, Wentao Zhao, Jiahao Chen, Xin Liu, Kangyao Huang, Yu Luo, and Huaping
  Liu.
\newblock {TimelyDAgger: Timing-Aware Expert Querying for VLA Policy
  Improvement}.
\newblock \emph{arXiv preprint arXiv:2609.33157v2}, 2026{\natexlab{b}}.

\bibitem[Zhou et~al.(2026)Zhou, Luo, Cao, Xiao, Peng, Li, Tian, Lian, Wang, Ma,
  Ivanovic, Pavone, and Ding]{verifine2026}
Zewei Zhou, Rachel Luo, Yulong Cao, Chaowei Xiao, Chensheng Peng, Boyi Li,
  Thomas Tian, Zheng Lian, Yan Wang, Jiaqi Ma, Boris Ivanovic, Marco Pavone,
  and Wenhao Ding.
\newblock {VeriFine: Scaling Verification for Self-Improvement in Embodied
  Reasoning}.
\newblock \emph{arXiv preprint arXiv:2610.08761v1}, 2026.

\end{thebibliography}
